\ifdefined\pdfminorversion\pdfminorversion=7\relax\fi
\documentclass[10pt,twocolumn,letterpaper]{article}
\usepackage[pagenumbers]{cvpr}
\usepackage{mathtools,amsthm}
\usepackage{algorithm,algorithmic}
\usepackage{microtype}
\usepackage{flushend}
\usepackage[skins]{tcolorbox}
\providecommand{\doi}[1]{\href{https://doi.org/#1}{doi:\nolinkurl{#1}}}

\theoremstyle{plain}
\newtheorem{proposition}{Proposition}
\newtheorem{lemma}{Lemma}
\newtheorem{corollary}{Corollary}
\newcommand{\CONE}{\textsc{Cone}}
\newcommand{\CARVE}{\textsc{Carve}}
\newcommand{\FULL}{\textsc{Full}}
\newcommand{\tablesize}{\small}
\definecolor{cvprblue}{rgb}{0.21,0.49,0.74}
\usepackage[pagebackref,breaklinks,colorlinks,allcolors=cvprblue]{hyperref}
\title{Light-Cone Monte Carlo: Exact Batched Incremental Inference of Message-Passing Networks inside Metropolis Chains}
\newcommand{\paperAuthorNames}{%
\mbox{Haipeng Yuan\textsuperscript{1,2,4}},
\mbox{Ruge Zhang\textsuperscript{1,2,4}},
\mbox{Haozhi Han\textsuperscript{3,4}},
\mbox{Ting Cao\textsuperscript{4}},
\mbox{Yunxin Liu\textsuperscript{4}},
\mbox{Yifeng Chen\textsuperscript{3}},
\mbox{Yunquan Zhang\textsuperscript{1,\dag}},
and \mbox{Kun Li\textsuperscript{4,\dag}}}
\newcommand{\paperAuthorMetadata}{Haipeng Yuan, Ruge Zhang, Haozhi Han, Yunquan Zhang, Ting Cao, Yunxin Liu, Yifeng Chen, Kun Li}
\newcommand{\paperAffiliations}{%
\textsuperscript{1}Institute of Computing Technology, Chinese Academy of Sciences, Beijing, China\\
\textsuperscript{2}School of Computer Science and Technology, University of Chinese Academy of Sciences, Beijing, China\\
\textsuperscript{3}School of Computer Science, Peking University\\
\textsuperscript{4}Institute for AI Industry Research, Tsinghua University
}
\newcommand{\paperEqualContribution}{}
\newcommand{\paperCorrespondingAuthor}{\textsuperscript{\dag}Corresponding author.}
\newcommand{\paperEmail}{\href{mailto:likun@air.tsinghua.edu.cn}{\textcolor{FrontTitleBlue}{likun@air.tsinghua.edu.cn}}}
\newcommand{\paperDate}{December 16, 2026}
\author{\paperAuthorNames}

\hypersetup{pdftitle={\thetitle},pdfauthor={\paperAuthorMetadata},
  pdfkeywords={Markov chain Monte Carlo, graph neural networks, incremental inference, interatomic potentials, parallel MCMC, mixed precision}}
\definecolor{FrontBoxBlue}{HTML}{F0F4F8}
\definecolor{FrontTitleBlue}{HTML}{2F5DA8}
\definecolor{FrontTitleRed}{HTML}{8F1D2C}
\newtcolorbox{frontmatterbox}{
  enhanced, width=\textwidth,
  colback=FrontBoxBlue, colframe=FrontBoxBlue,
  boxrule=0pt, arc=12pt, outer arc=12pt,
  left=8mm, right=8mm, top=7mm, bottom=7mm,
  before skip=0pt, after skip=5mm
}
\makeatletter
\newcommand{\makepaperfrontmatter}[1]{%
  \twocolumn[{%
    \begin{@twocolumnfalse}
    \vspace*{-9mm}%
    \begin{frontmatterbox}
      {\raggedright\fontfamily{phv}\fontsize{18}{21.5}\selectfont\bfseries
        {\itshape\color{FrontTitleBlue}\textcolor{FrontTitleRed}{Light-Cone} Monte Carlo:}\\
        Exact Batched Incremental Inference of\\
        Message-Passing Networks inside Metropolis Chains\par}
      \vspace{0.38cm}
      {\raggedright\fontfamily{phv}\fontsize{10.4}{13.4}\selectfont\bfseries
        \strut\paperAuthorNames\par}
      \vspace{0.22cm}
      {\raggedright\fontsize{9.7}{11.9}\selectfont\normalfont
        \strut\paperAffiliations\par
        \ifx\paperEqualContribution\@empty
          \ifx\paperCorrespondingAuthor\@empty\else
            \vspace{0.10cm}\paperCorrespondingAuthor\par
          \fi
        \else
          \vspace{0.10cm}\paperEqualContribution\quad\paperCorrespondingAuthor\par
        \fi}
      \vspace{0.44cm}
      {\fontsize{9.8}{12.1}\selectfont\normalfont
        \setlength{\parindent}{0pt}%
        \renewenvironment{abstract}{\ignorespaces}{\par}%
        #1}%
      \par\vspace{0.38cm}
      \noindent\begin{minipage}[b]{0.56\linewidth}
        \raggedright\fontsize{9.7}{12.8}\selectfont\normalfont
        {\fontfamily{phv}\selectfont\bfseries Date:} \paperDate\par
        {\fontfamily{phv}\selectfont\bfseries Email:} \paperEmail\par
      \end{minipage}\hfill
      \begin{minipage}[b]{0.42\linewidth}
        \raggedleft
        \href{https://air.tsinghua.edu.cn/}{\raisebox{0.01in}{\includegraphics[height=0.28in]{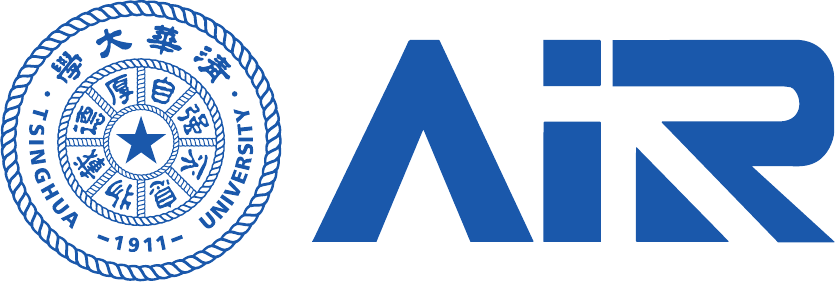}}}\par
      \end{minipage}
    \end{frontmatterbox}
    \end{@twocolumnfalse}
  }]%
}
\makeatother

\makeatletter
\def\cvprsection{\@startsection{section}{1}{\z@}
  {-8pt plus -2pt minus -1pt}{5pt}{\large\bf}}
\def\cvprsubsection{\@startsection{subsection}{2}{\z@}
  {-6pt plus -1pt minus -1pt}{4pt}{\elvbf\raggedright\hyphenpenalty=10000\relax}}
\def\cvprsubsubsection{\@startsection{subsubsection}{3}{\z@}
  {-5pt plus -1pt minus -1pt}{2pt}{\tenbf\raggedright}}
\makeatother

\begin{document}
\makepaperfrontmatter{\begin{abstract}
Metropolis sampling with a graph neural network requires many energy evaluations, each of which may change the inputs to the next. We introduce Light-Cone Monte Carlo, a method that evaluates local edits in parallel and retains intermediate features across acceptances and rejections. For an $L$-layer network with one-hop updates on a fixed graph, we prove that edits more than $2L$ hops apart can share a cache snapshot. Committing any accepted subset restores the exact cached features of a fresh forward pass, and a nonlinear readout of a pooled summary requires only the acceptance tests to run in order. Across seven interatomic potentials, double-precision energy differences agree with full evaluation to within $3\times10^{-9}$\,eV. On a 128,000-atom alloy, caching intermediate features reduces steady-state time per trial by 3.2--8.8$\times$ over optimised local recomputation across four potentials in both double and mixed precision.
\end{abstract}
}
\section{Introduction}
\label{sec:intro}

\begin{figure*}[t]
  \centering
  \includegraphics[width=\textwidth]{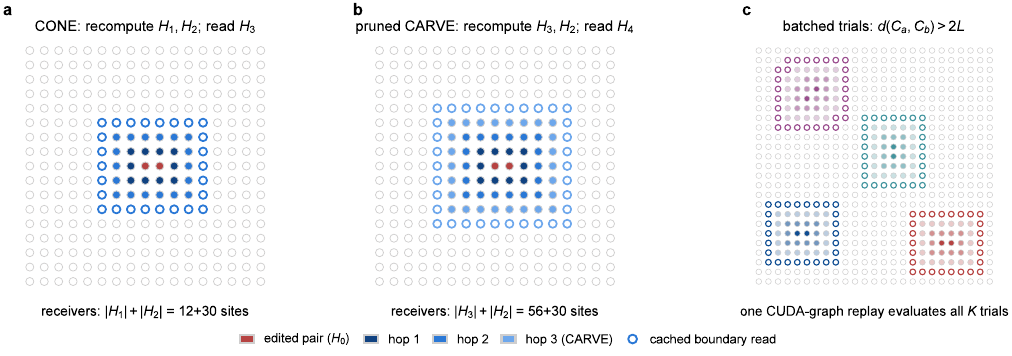}
  \caption{A swap on a two-dimensional lattice with $L=2$. The red sites form the edited set $C$. Shading indicates distance from $C$. (a)~\CONE{} updates layer $l$ on $H_l$, the sites within $l$ hops of $C$. (b)~Pruned \CARVE{} recomputes it on $H_{2L-l}$. (c)~Trials separated by more than $2L$ hops share a snapshot (\cref{prop:batch}).}
  \label{fig:cone}
\end{figure*}

Exchanging two unlike atoms on a lattice changes just two labels in a learned energy model. The swap can affect thousands of intermediate features (\cref{fig:cone}). A Metropolis chain may accept the swap, in which case the next trial needs all those changes, or reject it, in which case the original features must remain available. Predicting the energy of several proposed swaps in parallel leaves a further question. \emph{Which intermediate features can the next trial safely reuse once the acceptance decisions are known?}

This question arises when sampling chemical order with pretrained machine-learning interatomic potentials (MLIPs) \citep{Batatia2025MACEMP,Park2024SevenNet,Yang2024MatterSim,Rhodes2025Orb,Kavanagh2026Foundation}. A sweep of an $N$-atom alloy makes $N$ proposals. Even an implementation that stores site energies and recomputes only affected outputs must trace their dependencies back through every layer. For the five-layer SevenNet-MF potential, one swap can require 24,662 first-layer updates to evaluate 4,642 affected outputs, even though only 78 first-layer records can change (\cref{fig:principle}c).

Checking only current energy differences can miss cache corruption. At exactly $2L$ hops, 407 of 800 tested pairs agreed with sequential execution on the second energy increment to within $10^{-9}$\,eV while leaving a cached feature outside tolerance; increasing the separation by one hop eliminated all discrepancies (\cref{sec:exp-exact}).

Incremental inference reuses activations after edits to graphs and images \citep{Wu2023InkStream,Naman2025Ripple,Nakandala2019}. Spatial Monte Carlo methods exploit independence between separated moves \citep{Gonzalez2011ParallelGibbs,Anderson2013,Sadigh2012}. We connect these ideas by tracking the records that each trial reads and writes at every layer. This lets us exclude conflicts before running the network, even though the subset of edits that will survive is unknown.

\textbf{Contributions.} First, we give a single separation condition for node, bond and edge records. It guarantees that committing \emph{any} accepted subset restores every layer of the network. A three-site example shows how a stale feature can change a later decision even when both current decisions agree. We also show how to handle a nonlinear pooled readout and give a sufficient condition for irreducibility of fixed-size swap batches (\cref{sec:method}).

Second, we model the compute saved by each cached layer, validate the layer-weighted speedup estimate against a pruned local baseline across architectures, depths and devices, and characterise the regimes governed by cache memory and host scheduling (\cref{sec:cost,sec:exp-cost}).

Third, we implement the method for seven potentials across five families, verify energy differences, committed state and acceptance probabilities, and show for MatterSim-5M at 1,200\,K that mixed precision with local double-precision differencing preserves seven alloy-order means within $\pm0.002$ (\cref{sec:exp}).

\section{Setting}
\label{sec:setting}

\textbf{Graph potentials.} Atoms form a fixed, undirected radius graph $G=(V,E)$ with $N$ sites. The cutoffs of 5--7\,\AA{} give 26--64 neighbours per site in our body-centred cubic (bcc) lattices. Each message-passing layer aggregates information from the closed neighbourhood $N[i]$ of each site $i$. The message-passing models in \cref{tab:models} have two to five such layers. We also study a strictly local potential with effective radius $L=1$.

\textbf{Metropolis updates.} Positions and bonds stay fixed. A swap exchanges the species $\sigma$ on a first-shell pair $C=\{c,p\}$. A semi-grand-canonical flip changes the species at $C=\{c\}$. Write $H_l(C)=\{i:d_G(i,C)\le l\}$ and $d(A,B)=\min_{i\in A,j\in B}d_G(i,j)$. We use the proposed sites even when the two species coincide.

\textbf{Three evaluation strategies.} \FULL{} recomputes all $N$ sites. A naive local baseline (naive \CARVE{}) recomputes every layer on the full $2L$-hop set $H_{2L}$. Pruned \CARVE{} stores per-site outputs and prunes each layer to the sites needed for $H_L$: layer $L-1$ on $H_{L+1}$ and, recursively, layer $l$ on $H_{2L-l}$. \CONE{} caches each layer and updates only $H_l$ at layer $l$, reversing how receiver sets grow with depth (\cref{fig:cone}).

\begin{table}[t]
  \caption{Potentials, cached state and measured fp32 cache size. The local model uses a one-hop neighbourhood.}
  \label{tab:models}
  \vskip 0.05in
  \centering\tablesize\setlength{\tabcolsep}{3pt}
  \begin{tabular}{@{}lrrlr@{}}
    \toprule
    Model & $L$ & $r_c$ (\AA) & state & kB/atom \\
    \midrule
    MACE-MP-0b3 & 2 & 6 & node & 4.1 \\
    MatterSim-v1-1M / 5M & 3 / 4 & 5 & node + bond & 123$^\ast$ \\
    SevenNet-0 & 5 & 5 & node & 17 \\
    SevenNet-MF-ompa & 5 & 6 & node & 38 \\
    Orb-v3$^\dagger$ & 5 & 6 & node + edge & 302 \\
    Allegro-OAM-L & local & 7 & --- & --- \\
    \bottomrule
  \end{tabular}
  \vskip 0.02in
  {\footnotesize $^\ast$5M model. $^\dagger$Global readout. Model sources: \citep{Batatia2022MACE,Batatia2025MACEMP,Yang2024MatterSim,Park2024SevenNet,Kim2025SevenNetMF,Rhodes2025Orb,Musaelian2023Allegro,Kavanagh2026Foundation}.}
\end{table}

\section{Method}
\label{sec:method}

\subsection{Site records and the light cone}

At level $l$ the \emph{record} $r_i^{(l)}$ holds the node feature at $i$ and any edge or bond states whose receiver is $i$. Level 0 holds the species. We require two properties.

\textbf{(A1) One-hop dependence.} $r_i^{(l)}$ is a function of fixed geometry and of the records of levels $0,\dots,l-1$ on $N[i]$.

\textbf{(A2) Readout.} A site-additive energy sums functions of each site's records over levels $0,\ldots,L$. We also allow $E=g(S)+E_{\mathrm{loc}}$, where $S=\sum_i\phi(r_i^{(L)})$ and $g$ can be nonlinear. The local term sums single-site reference energies and pair energies on graph edges. Each term depends only on the labels and fixed geometry of the sites involved.

\begin{lemma}[light cone]\label{lem:cone}
Under (A1), changing the species on $C$ changes level-$l$ records only on $H_l$. For a site-additive readout, $\Delta E$ is a sum over $H_L$. For a global readout, $\Delta E=g(S+\Delta S)-g(S)+\Delta E_{\mathrm{loc}}$ with $S=\sum_i\phi(r_i^{(L)})$ and $\Delta S$ a sum over $H_L$.
\end{lemma}

At level zero only labels on $C$ change. By (A1), each layer extends the affected set by at most one hop, so induction gives $H_l$. In either readout, contributions outside $H_L$ cancel. Grouping directed edges by receiver lets a single set $H_l$ index updates to both node and edge features.

\subsection{Which trials can share a snapshot?}

Each trial reads a common snapshot and stores its proposed changes privately. We first fix the proposals and their independent uniforms, then consider how proposals are drawn.

\begin{proposition}\label{prop:batch}
Assume (A1)--(A2), an exact initial cache and exact arithmetic. For pair terms in $E_{\mathrm{loc}}$ take $L\geq1$. Let the $K$ proposed edits satisfy $d(C_a,C_b)>2L$ for all $a\ne b$.
\begin{enumerate}
\item For \emph{any} subset of edits, writing their proposed records on $H_l(C_k)$ at each level $l$ gives the cache of a fresh forward pass on the jointly edited configuration.
\item For site-additive energies the decisions match sequential Metropolis in any order. For a global readout, compute $(\Delta S_k,\Delta E_{\mathrm{loc},k})$ in parallel and update $S$ after each acceptance in proposal order. This matches sequential Metropolis in that order.
\item With the symmetric proposals and geometry-dependent schedule below, the batch preserves the target law.
\end{enumerate}
\end{proposition}

\begin{figure*}[t]
  \centering
  \includegraphics[width=\textwidth]{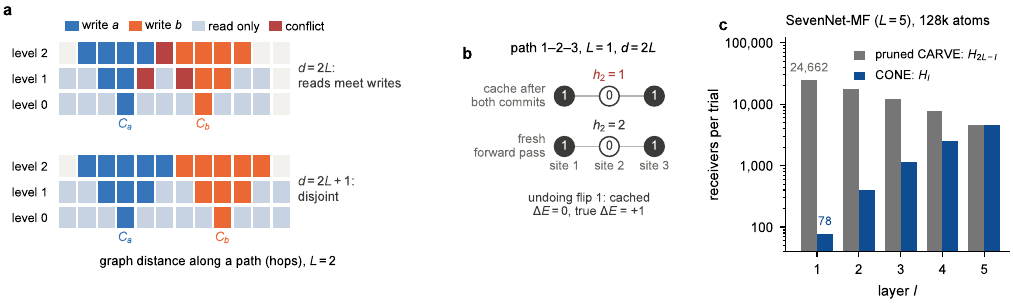}
  \caption{Why the separation must exceed $2L$. (a)~Two trials on a path with $L=2$, drawn by graph distance and record level. Each trial writes level $m$ on $H_m$ and reads levels below $L$ within $H_{L+1}$. At $d=2L$ one trial's reads meet the other's writes, and the level-$L$ write sets share a site. At $d=2L+1$ they are disjoint (\cref{prop:batch}). (b)~The three-site example in the text, with $L=1$. After both private copies commit, the cached $h_2$ is 1, whereas a fresh pass gives 2. (c)~Receivers per trial at each layer for SevenNet-MF at 128,000 atoms. \CONE{} updates $H_l$ and pruned \CARVE{} recomputes $H_{2L-l}$.}
  \label{fig:principle}
\end{figure*}

\textit{Proof sketch.} Trial $a$ at layer $l$ reads level $m<l$ within $H_{l+1}(C_a)$. Trial $b$ writes level $m$ only on $H_m(C_b)$. An overlap would imply $d(C_a,C_b)\le l+1+m\le 2L$ (\cref{fig:principle}a). The write sets at each level are disjoint as well. Thus each private update remains valid after any other commits. Only the pooled summary couples decisions through $g$.

Draw ordered centres using geometry alone, enforcing separation for every possible partner. At each centre choose a first-shell neighbour uniformly, keeping equal-species swaps, or choose another species uniformly for a flip. Each step preserves $\pi\propto\exp[-\beta(E-\sum_s\mu_s N_s)]$, where $N_s$ counts species $s$ and $\beta=1/(k_BT)$. The chemical term cancels for swaps. Mixing products of these kernels over a state-independent schedule preserves $\pi$. Equality of trajectories refers to the same proposals and uniforms.

\textbf{Why the strict inequality matters.} On path $1$--$2$--$3$ (\cref{fig:principle}b), start at $x=(0,0,0)$ with $h_i=\sum_{j\sim i}x_j$ and $E=-\sum_i h_i$. Flipping both endpoints ($d=2L=2$) gives $\Delta E=-1$ each, so both accept; committing both private copies leaves $h_2=1$ instead of $2$. Undoing flip~1 then costs $+1$, whereas the stale cache predicts $0$, reversing the decision at $\beta=1$, $u=1/2$. Repeating the neighbour sum on a length-$2L$ path gives the same midpoint conflict at layer $L$, so the bound is sharp.

\textbf{Ordering decisions for a nonlinear head.} For $g(S)=S^2$, take $S=0$, two separated edits with $\Delta S_k=1$ and no local energy change. With $\beta=1$ and both uniforms equal to 0.2, the first acceptance probability is $e^{-1}$, so the first edit passes. Its acceptance reduces the second probability to $e^{-3}$, so the second edit fails. Using the old $S$ for both tests would accept both. Orb needs this ordered step for a 256-dimensional summary.

\subsection{Can fixed-size batches reach every~arrangement?}

Invariance alone allows disjoint communicating classes. For example, with constant energy and distinct labels, each batch of two swaps applies an even permutation. Alloys contain repeated species, which removes this obstruction under a condition on the batch sampler.

\begin{corollary}[Single-phase swaps]\label{cor:reach}
Let $P$ be the batch kernel of \cref{prop:batch} on a connected first-shell swap graph at fixed composition. Suppose at least two sites carry the same species, energies are finite and $T>0$. Each centre must occur in some legal ordered batch that can be drawn twice in succession, and every combination of partner directions must have positive probability. Then $P$ is irreducible and aperiodic at batch boundaries.
\end{corollary}

\begin{proof}
Choose a centre $c$ and two of its neighbours $p,q$. Repeat the same batch with the same directions except at $c$, where the first partner is $p$ and the second is $q$. All acceptances have positive probability. Since other swaps have disjoint endpoints, they cancel in pairs. This realises $(c\ q)(c\ p)$ in two batches.

Let $t_0,\ldots,t_s$ be edge transpositions along a sequence of adjacent edges. Then
\[
 t_0t_s=(t_0t_1)(t_1t_2)\cdots(t_{s-1}t_s).
\]
Connectivity lets us pair arbitrary edge transpositions this way. Edge transpositions generate every permutation, so repeated applications of $P^2$ realise every even permutation. An odd permutation reaching a desired arrangement can be made even by first exchanging two identical labels. Thus $P^2$ is irreducible. Repeating a fully accepted batch unchanged gives $P^2(x,x)>0$. Hence $P^2$ and, on this finite space, $P$ are aperiodic and irreducible.
\end{proof}

\textbf{Implementing the separation test.} For a centre separation of at least $D_{\mathrm{sep}}$, a sufficient choice is $D_{\mathrm{sep}}>2Lr_{\max}+2r_{\mathrm{pair}}$, using upper bounds on bond and partner distances. We test the graph-distance boundary in \cref{sec:exp-exact}.

\subsection{Computing energy differences in mixed~precision}
\label{sec:numerics}

Subtracting two extensive fp32 energies can lose a local change on the scale of $k_BT$. We form and sum differences of affected site outputs in fp64. For proposals drawn on the same states, define the probability of a decision mismatch
\begingroup\small
\begin{equation}
D(T)=\mathbb{E}\big|\min(1,e^{-\Delta F_{32}/k_BT})-\min(1,e^{-\Delta F_{64}/k_BT})\big|,
\end{equation}
\endgroup
where $\Delta F=\Delta E-\sum_s\mu_s\Delta N_s$ equals $\Delta E$ for swaps. The absolute difference integrates over a shared uniform. The expectation is over configurations and proposals. The subscripts denote mixed and double precision. SevenNet-MF retains fp64 weights in its two readout layers. For global-readout models such as Orb, where rounding across unchanged sites can produce a nonzero increment even for a null swap, we evaluate the edited and unedited cones together and difference their outputs. We verify our fp64 implementations against full forward passes and evaluate mixed precision empirically in \cref{sec:exp-precision}.

\subsection{Estimating the benefit of caching}
\label{sec:cost}

For a near-regular graph of degree $\bar d$, let $c_l$ be the time per receiver edge at layer $l$ in a full forward pass. If these costs transfer to the receiver sets $R_l^{(s)}$ of strategy $s$, then
\begin{equation}
T_s\approx\gamma_s\bar d\sum_{l=1}^{L}c_l|R_l^{(s)}|,\quad
\frac{T_{\CARVE}}{T_{\CONE}}\approx\frac{\sum_l c_l|H_{2L-l}|}{\sum_l c_l|H_l|}.
\label{eq:law}
\end{equation}
The ratio assumes comparable efficiency factors $\gamma_s$ at feasible batch sizes. Because \cref{eq:law} models device edge compute, host scheduling, memory traffic and initialisation enter as additional overheads. Irregular graphs require actual edge counts. As depth grows, caching saves more early-layer work relative to \CARVE{}, while the affected fraction of a fixed box grows relative to \FULL{}. For an fp32 node cache of width $W$ per layer and $M$ bytes available, $N\le M/(4LW)$. For one \FULL{} pass per trial, the same approximation gives an optimistic ceiling from cache capacity alone
\begin{equation}
\left(\frac{T_{\FULL}}{T_{\CONE}}\right)_{\max}\approx\frac{M\sum_l c_l}{4LW\sum_l c_l|H_l|},
\label{eq:mem}
\end{equation}
which reduces to $M/(4W\sum_l|H_l|)$ for equal layer costs. Edges, workspaces and temporary buffers reduce the feasible size.

The formulation above targets fixed-graph label edits under one-hop message passing (A1); architectures with global attention fall outside this scope, and moving atoms or changing connectivity requires rebuilding neighbour and hop tables between updates.

\section{A GPU Sampler}
\label{sec:engine}

\begin{algorithm}[t]
  \caption{One batch of Light-Cone Monte Carlo}
  \label{alg:batch}
  \begin{algorithmic}
    \REQUIRE Snapshot $r$, edits on separated sets $C_k$, uniforms $u_k$, optional summary $S$, $\beta$ and $\mu$
    \FOR{each trial $k$ in parallel}
      \STATE Set private level 0 to the proposed labels on $C_k$.
      \FOR{$l=1,\ldots,L$}
        \STATE Compute private records on $H_l(C_k)$ using private earlier records where available and $r$ elsewhere.
      \ENDFOR
      \STATE Sum new minus old site outputs on $H_L(C_k)$ to obtain $\Delta E_k$ or $\Delta S_k$. For a global head also compute $\Delta E_{\mathrm{loc},k}$ on $C_k$ and incident edges.
    \ENDFOR
    \FOR{$k=1,\ldots,K$ (parallel for site-additive energies)}
      \IF{global readout}
        \STATE $\Delta E_k\gets g(S+\Delta S_k)-g(S)+\Delta E_{\mathrm{loc},k}$
      \ENDIF
      \STATE $w_k\gets\Delta E_k-\sum_s\mu_s\Delta N_{s,k}$
      \IF{$u_k<\min(1,\exp(-\beta w_k))$}
        \STATE Mark $k$ accepted and add $\Delta S_k$ to $S$ if present.
      \ENDIF
    \ENDFOR
    \STATE Commit accepted labels, records and site outputs. Discard all rejected proposals.
  \end{algorithmic}
\end{algorithm}

\textbf{Static shapes.} On a periodic lattice with fixed connectivity, we store sorted offsets for each swap direction and hop level. Adding the centre to these offsets produces fixed-shape index tensors for all $K$ trials. Off lattice we rebuild per-atom hop tables after each molecular dynamics segment and pad with a ghost node.

\textbf{Execution.} \Cref{alg:batch} gives a batch update. The host uploads a chunk of batches at a time. A CUDA graph replay processes one batch, including decisions and commits, while the host prepares the next chunk. Both \CONE{} and pruned \CARVE{} use species lookups for first-layer projections, receiver-only computation and graph replay. Only \CONE{} retains intermediate records between trials. We check each adapter against the official fp64 forward and initialise the cache in receiver chunks.

\textbf{Multiple GPUs.} We partition a box into blocks with halos. Within a phase, every read must lie inside a block and its halo, simultaneously active zones must be separated by at least $D_{\mathrm{sep}}$, and GPU write regions must be disjoint. GPUs exchange modified rows with checksums after each phase. This gives a product of invariant kernels for site-additive energies. A nonlinear global head would require coordinating decisions across GPUs.

\section{Experiments}
\label{sec:exp}

\textbf{Setup.} We use up to eight 80\,GB NVIDIA A800 GPUs on one PCIe node and a second node with 24\,GB RTX 4090\,D GPUs. Unless stated otherwise, trials swap nearest neighbours in equiatomic bcc MoNbTaW at 1,200\,K. We also test face-centred cubic (fcc) CuNi. One sweep comprises $N$ attempted swaps, including proposals that leave the labels unchanged. The main comparison uses the same engine for pruned \CARVE{} and \CONE{}, each at its best tested feasible $K$. Times are steady-state wall time per trial, including graph replay, proposal generation and synchronisation, and exclude initialisation unless indicated. Each ratio divides times from one clock. Only the test of \cref{eq:law}, which models device work, uses CUDA-event device time; wall time changes those ratios by under 0.1\% except in two host-limited configurations (\cref{sec:exp-cost}). We disable TF32. Hereafter, mixed precision denotes fp32 inference with local fp64 differencing (\cref{sec:numerics}).

\subsection{Exactness}
\label{sec:exp-exact}

\begin{table}[t]
  \caption{Maximum absolute errors in fp64 $\Delta E$ (eV) against full forward passes (ref.) and sequential execution over 200 batched swaps (batch). The reference counts in row order are 120, 240, 160, 200, 80, 40 and 20. Batch checks use $K=8$ for MACE and $K=2$ otherwise.}
  \label{tab:exact}
  \vskip 0.05in
  \centering\tablesize
  \begin{tabular}{@{}lrll@{}}
    \toprule
    Model & atoms & max error, ref. & max error, batch \\
    \midrule
    MACE-MP-0b3 & 35,152 & $1.4\times10^{-9}$ & $1.1\times10^{-13}$ \\
    SevenNet-0 & 35,152 & $7.5\times10^{-11}$ & $1.9\times10^{-13}$ \\
    MatterSim-1M & 35,152 & $2.34\times10^{-9}$ & $1.0\times10^{-13}$ \\
    MatterSim-5M & 35,152 & $1.7\times10^{-9}$ & $2.1\times10^{-13}$ \\
    SevenNet-MF & 27,648 & $5.5\times10^{-11}$ & $2.6\times10^{-13}$ \\
    Allegro-OAM-L & 8,192 & $1.4\times10^{-11}$ & $6.9\times10^{-14}$ \\
    Orb-v3 & 27,648 & $2.4\times10^{-10}$ & $2.9\times10^{-11}$ \\
    \bottomrule
  \end{tabular}
\end{table}

Across seven potentials, maximum absolute errors in fp64 $\Delta E$ range from $1.4\times10^{-11}$ to $2.34\times10^{-9}$\,eV against full forward evaluation and from $6.9\times10^{-14}$ to $2.9\times10^{-11}$\,eV against sequential execution (\cref{tab:exact}). Every Metropolis decision matched across all batched comparisons and across 22 longer trajectories of 500--10,000 trials on MACE, MatterSim-1M and SevenNet-0.

Boundary tests confirm that the strict inequality $d>2L$ is necessary in practice. When pairs are placed at $d=2L$, 55--93\% of pairs per model leave a cached feature discrepancy above $10^{-9}$, whereas only 0--2\% exceed $10^{-9}$\,eV in the second energy increment for four of the five tested models (95\% for MACE). At $d=2L+1$, all 800 pairs stay within both tolerances.

\textbf{Committed state and nonlinear readouts.} On Orb-v3 ($L=5$, $d=11$), checking all four acceptance/rejection combinations across four swap pairs confirms that committed node and incoming-edge records match a fresh full forward pass to within $6.0\times10^{-14}$, and subsequent re-toggled energy increments match within $1.04\times10^{-10}$\,eV. Under threshold pairs where the first acceptance shifts the second acceptance probability, ordered evaluation of the pooled summary $S$ matches sequential Metropolis whereas parallel evaluation from the initial $S$ reverses the second decision.

\subsection{What accounts for the speedup?}
\label{sec:exp-speed}

\begin{table}[t]
  \caption{Steady-state \CONE{} wall time (ms/trial) at 128,000 atoms and speedup over pruned \CARVE{} and batched \FULL{} at matched precision.}
  \label{tab:speed}
  \vskip 0.05in
  \centering\tablesize
  \setlength{\tabcolsep}{3pt}\begin{tabular}{@{}lrrrrr@{}}
    \toprule
    & \multicolumn{3}{c}{mixed} & \multicolumn{2}{c}{fp64} \\
    \cmidrule(lr){2-4}\cmidrule(l){5-6}
    Model ($L$) & ms & \CARVE{} & \FULL{} & ms & \CARVE{} \\
    \midrule
    MACE (2) & 1.16 & 3.48$\times$ & 16.5$\times$ & 1.66 & 3.23$\times$ \\
    MatterSim-1M (3) & 1.88 & 4.49$\times$ & 52.4$\times$ & 2.37 & 4.59$\times$ \\
    SevenNet-0 (5) & 9.68 & 8.69$\times$ & 24.2$\times$ & 15.5 & 8.81$\times$ \\
    SevenNet-MF (5) & 219 & 7.67$\times$ & --- & 353 & 7.62$\times$ \\
    \bottomrule
  \end{tabular}
\end{table}

At 128,000 atoms, caching intermediate activations reduces steady-state trial time by 3.48--8.69$\times$ over pruned local recomputation in mixed precision and 3.23--8.81$\times$ in fp64 (\cref{tab:speed}). Against a batched \FULL{} baseline that evaluates the same $K$ separated edits in one full forward pass ($K=32,8,8$), \CONE{} is 16.5--52.4$\times$ faster.

\textbf{Batch size and shared receivers.} On SevenNet-0 at matched $K=4$, \CONE{} achieves an 8.52$\times$ median wall-time speedup across eight paired seeds (range 8.35--8.68$\times$); because both strategies use identical proposals and uniforms at equal $K$ and generate the same chain in exact arithmetic, this ratio transfers directly to cost per effective sample. Deduplicating shared \CARVE{} receivers across a batch would cut its estimated edge work by only 0.83\%.

\begin{figure}[t]
  \centering
  \includegraphics[width=\columnwidth]{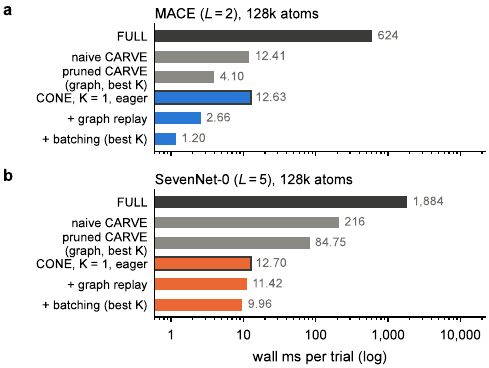}
  \caption{Execution ablation at 128,000 atoms, measured separately from \cref{tab:speed} and the matched eager comparison in the text. Wall time as optimisations are added to \CONE{} (mean of three runs, proposals buffered on device). Grey bars: separately optimised baselines; outlined bars: eager \CONE{} at $K=1$.}
  \label{fig:ablation}
\end{figure}

\textbf{Matched ablation.} In matched eager mode at $K=1$, layer caching speeds up five-layer SevenNet-0 by 6.83$\times$ while adding a 2.4\% launch overhead on two-layer MACE. Adding CUDA graph replay and batching amortises launch overhead (\cref{fig:ablation}), yielding the 3.48$\times$ steady-state gain on MACE; extra setup breaks even within 229 trials at 35,152 atoms and adds no overhead at 128,000.

\subsection{How accurately does layer work predict~speedup?}
\label{sec:exp-cost}

\begin{figure*}[t]
  \centering
  \includegraphics[width=\textwidth]{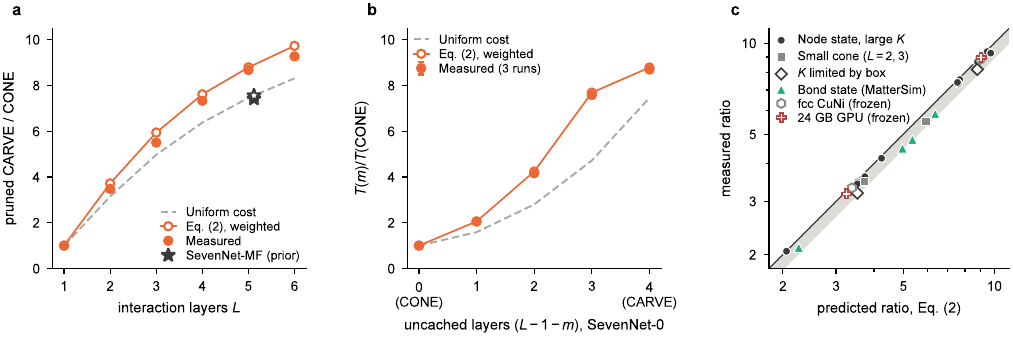}
  \caption{Testing \cref{eq:law}. (a)~Pruned \CARVE/\CONE{} for the SevenNet architecture with random weights. Open circles use measured layer costs; the dashed line assumes equal costs; stars mark the prior prediction and measurement for SevenNet-MF. (b)~Partial caching of the first $m$ layers in SevenNet-0. (c)~Predicted and measured device-time ratios for all 24 comparisons. The band covers residuals from $-11\%$ to zero.}
  \label{fig:cost}
\end{figure*}

\textbf{Predicting unseen models, lattices and devices.} Using full-pass layer costs measured before Monte Carlo timing, \cref{eq:law} predicts a 7.56$\times$ speedup for SevenNet-MF against 7.42$\times$ measured in one process (7.60$\times$ under uniform layer weights; three later processes gave 7.67$\times$), and transferring the efficiency factor $\gamma_s$ from SevenNet-0 predicts 232\,ms per trial against 222\,ms measured. On fcc CuNi and on a second GPU (RTX 4090\,D, using device-specific layer costs), predicted ratios stay within 2.3\% of measurement (\cref{fig:cost}c).

\textbf{Depth scaling and overhead.} Across synthetic SevenNet depths from $L=2$ to $L=6$, the device-time speedup rises from 3.48$\times$ to 9.27$\times$, tracking the layer-weighted curve closely because middle message-passing layers dominate runtime (\cref{fig:cost}a). Across all 24 comparisons spanning models, partial caching depths (caching only the first $m$ layers), lattices and GPUs, measured device-time ratios fall 0.2--10.4\% below prediction (\cref{fig:cost}c), so \cref{eq:law} acts as an upper bound up to run-to-run variation of a few percent. Host scheduling lowers the wall-time ratio at $L=2$ to 2.90$\times$, 22\% below prediction.

\textbf{When does caching pay off?} These measurements yield four deployment rules before writing an adapter. First, time each layer in one full forward pass and evaluate \cref{eq:law} on the target lattice; because measured ratios stay at or below this estimate up to a few percent run-to-run variation, a prediction near one argues against caching. Second, pruned \CARVE{} recomputes extra receivers only below layer $L$, peaking at layer~1 (\cref{fig:principle}c), so gains grow with depth and early-layer cost (\cref{fig:cost}a). Third, shallow models benefit only once graph replay and batching remove eager launch overhead (\cref{fig:ablation}). Finally, the box must contain $H_{L+1}$ (9--19 cells per side here), the cache must fit \cref{eq:mem}, and short runs must amortise any extra setup.

\subsection{From decision errors to alloy observables}
\label{sec:exp-precision}

\begin{figure}[t]
  \centering
  \includegraphics[width=\columnwidth]{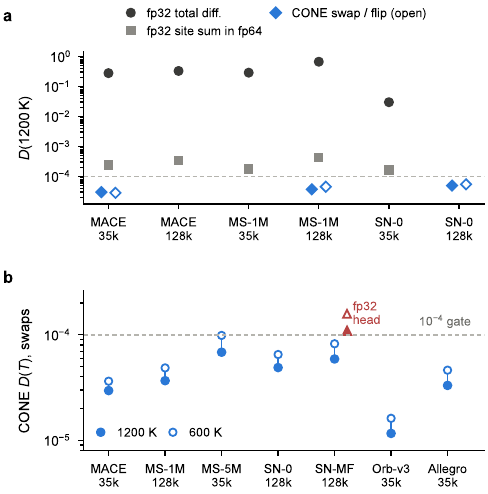}
  \caption{Estimated decision-disagreement probability $D(T)$ under a shared uniform. (a)~Three ways to form $\Delta E$ at 1,200\,K (filled: swaps; open: flips). (b)~Swaps at 1,200\,K (filled) and 600\,K (open) across all seven potentials; red marks the fp32 SevenNet-MF readout. The dashed $10^{-4}$ line marks the screening threshold.}
  \label{fig:precision}
\end{figure}

At 128,000 atoms, differencing total fp32 energies yields decision disagreement probabilities of 33--67\%. Forming local differences in fp64---together with the fp64 readout on SevenNet-MF and paired evaluation on Orb (\cref{sec:numerics})---reduces $D(T)$ below $10^{-4}$ on random configurations across all seven potentials at both 1,200\,K and 600\,K (\cref{fig:precision}; e.g., $8.60\times10^{-5}$ for MatterSim-5M at 600\,K over 50,000 proposals). For Orb, periodic cache refreshes kept the largest observed energy drift across 20 checkpoints at 150-trial intervals to $1.06\times10^{-4}$\,eV.

Because a single altered acceptance can separate two trajectories, we directly tested equivalence of ensemble means for MatterSim-5M on the 35,152-atom alloy at 1,200\,K using four 330-sweep chains per precision. We track B2 long-range order $\eta=|c^A_{\mathrm{Mo+W}}-c^B_{\mathrm{Mo+W}}|$ (the sublattice difference in Mo+W fraction) and all six first-shell Warren--Cowley short-range order parameters $\alpha_{ab}=1-p_{b|a}/c_b$, where $p_{b|a}$ is the fraction of $a$-neighbours that are $b$ and $c_b$ is the bulk fraction. All seven 90\% confidence intervals for fp64 minus mixed-precision mean differences lie inside the prespecified $\pm0.002$ equivalence margin (most extreme interval $[-0.00111,-0.00002]$ for Nb--Ta).

\subsection{Parallel throughput and sampling efficiency}
\label{sec:exp-scale}

\begin{table}[t]
  \caption{Strong scaling of mixed-precision wall time (ms/trial) on single-GPU-sized boxes ($K=32,8,8$ per GPU; speedups over 1 GPU in parentheses).}
  \label{tab:multigpu}
  \vskip 0.05in
  \centering\tablesize
  \begin{tabular}{@{}lrrrr@{}}
    \toprule
    Model, atoms & 1 GPU & 2 GPUs & 4 GPUs & 8 GPUs \\
    \midrule
    MACE, 1.77\,M & 1.202 & 0.607 & 0.304 & 0.152 \\
     & & (1.98$\times$) & (3.95$\times$) & (7.89$\times$) \\
    MatterSim-1M, 351\,k & 1.862 & 0.965 & 0.488 & --- \\
     & & (1.93$\times$) & (3.82$\times$) & \\
    SevenNet-0, 1.36\,M & 9.62 & 4.98 & 2.52 & --- \\
     & & (1.93$\times$) & (3.82$\times$) & \\
    \bottomrule
  \end{tabular}
\end{table}

With identical proposals, the decomposed and whole-system engines agreed on every decision in 34 fp64 runs across six potentials, up to 1.77 million atoms. On boxes that fit one GPU, four GPUs reach at least 95\% parallel efficiency (\cref{tab:multigpu}). Separate capacity runs reached 14.2 million MACE atoms and 10.9 million SevenNet-0 atoms on eight GPUs.

\textbf{Effective samples.} On MACE (27,648 atoms, disordered state), raising $K$ from 1 to 8 did not detectably change the integrated autocorrelation time of B2 order $\eta$ (ratio 0.98, 95\% interval 0.84--1.24). The prespecified cost comparison required $\hat R\le1.01$ on both energy and $\eta$, which only single-GPU $K=8$ met, so the projected steady-state cost for 400 effective $\eta$ samples (5.58 GPU hours at $K=1$, 2.79 at $K=8$) is post hoc. No arm met $\hat R\le1.01$ across all six pair observables.

\subsection{What can we infer about chemical order?}
\label{sec:app}

\begin{table}[t]
  \caption{Errors in swap energies against density functional theory (DFT) for 120 first-shell swaps in three equiatomic 128-atom MoNbTaW cells. MAE is in eV.}
  \label{tab:dft}
  \vskip 0.05in
  \centering\tablesize
  \begin{tabular}{@{}lrrr@{}}
    \toprule
    Model & $L$ & MAE & sign agreement \\
    \midrule
    Orb-v3 & 5 & 0.010 & 1.00 \\
    SevenNet-MF-ompa & 5 & 0.012 & 0.99 \\
    Allegro-OAM-L & local & 0.016 & 0.99 \\
    MatterSim-v1-5M & 4 & 0.017 & 1.00 \\
    MACE-MPA-0 & 2 & 0.025 & 0.94 \\
    \midrule
    MatterSim-v1-1M & 3 & 0.048 & 0.93 \\
    SevenNet-0 & 5 & 0.051 & 0.88 \\
    NEP89 & local & 0.075 & 0.83 \\
    MACE-MP-0b3 & 2 & 0.104 & 0.84 \\
    \bottomrule
  \end{tabular}
\end{table}

Alloy short-range order is commonly sampled through cluster expansions (CEs) fitted to density functional theory \citep{vandeWalle2002,Angqvist2019}. Light-Cone Monte Carlo makes direct sampling with pretrained deep potentials practical at tens of thousands of atoms. On 120 equiatomic MoNbTaW swaps, four pretrained potentials achieve swap-energy MAEs below 0.02\,eV against DFT (\cref{tab:dft}).

\textbf{Resolving chemical order at 35,152 atoms.} At 1,200\,K, four direct chains each for MatterSim-5M (on a fixed 0.02\,\AA{}-displaced lattice) and Allegro-OAM-L (on ideal bcc sites) resolve all six first-shell Warren--Cowley parameters with Monte Carlo standard errors of 0.0002--0.0004 ($\hat R\le1.0104$, ESS 367--807; two of 16 diagnostics narrowly miss the prespecified targets). At this precision, the two potential--geometry configurations separate cleanly across all six pairs by 0.0011--0.0123 (for instance, $-0.0123\pm0.0006$ for Nb--W and $-0.0011\pm0.0006$ for Ta--W). Because lattice displacement differs alongside the potential, these contrasts measure the combined effect of potential and geometry rather than model depth alone.

\textbf{Deep-model feasibility at off-equiatomic composition.} At Mo$_{0.375}$Nb$_{0.125}$Ta$_{0.125}$W$_{0.375}$ (C-hi), a five-layer SevenNet-MF light cone fits inside a 13,718-atom cell even though pruned \CARVE{} requires 24,662 unwrapped first-layer sites. Short, unconverged exploratory chains at this composition give first-shell order within 0.019 of a five-shell DFT pair CE (largest for $\alpha_{\mathrm{NbTa}}$, 0.334 vs.\ 0.353); longer trajectories are needed for converged surrogate ranking.

\section{Related Work}
\label{sec:related}

\textbf{Incremental inference.} Streaming GNNs update affected activations after graph edits \citep{Wu2023InkStream,Naman2025Ripple}, and incremental view maintenance accelerates CNN occlusion queries \citep{Nakandala2019}. Metropolis reuse also has precedents: C3 uses copy-on-write to restore cached calls after rejection \citep{Ritchie2016C3}, and SCALE caches convolutional activations in variational Monte Carlo \citep{Gu2026SCALE}.

\textbf{Combining reuse and separation.} Prior incremental MC engines (C3, SCALE) handle reuse and rollback for one chain, whereas parallel alloy samplers (SMC-X, SMC-AI, local LAMMPS/GPUMD) target short-range per-site potentials without hidden-layer caches. Batching multi-layer caching requires private updates to stay valid across all $2^K$ accept/reject outcomes, including edge states. \Cref{prop:batch} proves separation beyond $2L$ hops is sufficient and sharp: checking energy increments alone misses stale hidden features at $2L$ (\cref{sec:exp-exact}). For site-additive energies, committing accepted private records matches one incremental forward per edit; nonlinear pooled readouts need ordered acceptance tests over the updated summary (\cref{prop:batch}).

\textbf{Parallel sampling.} Chromatic Gibbs and checkerboard schemes update independent regions \citep{Gonzalez2011ParallelGibbs,Anderson2013}. Asynchronous samplers can incur bias \citep{Johnson2013Hogwild,DeSa2016AsyncGibbs}, while prefetching evaluates possible future states \citep{Brockwell2006}. Parallel alloy samplers use spatial partitions \citep{Sadigh2012,Liu2025SMCX,Liu2025SMCXdist,Liu2026SMCAI}. For a global concentration constraint, \citet{Sadigh2012} add a collective acceptance step; for a nonlinear pooled neural readout we test each acceptance in sequence on the updated summary. Whereas spatial schedulers pick separation from the energy range, we show strict $2L$-hop separation preserves every hidden node and edge layer across arbitrary commit subsets.

\textbf{Atomistic models.} Local energy differences accelerate swaps with finite-range potentials \citep{LAMMPS4559,Zichi2025,GPUMDmc,Liang2025NEP89} and tabulated rates in kinetic Monte Carlo \citep{Shang2021}. Pruned \CARVE{} represents the analogous per-site interface for deep networks. Neural samplers seek to reduce the number of energy queries \citep{Blessing2026JANUS,Min2026FrOGS}. Our method reduces work per query for a given proposal stream.

\section{Conclusion and Scope}
\label{sec:conclusion}

Light-Cone Monte Carlo enables exact batched incremental inference of message-passing networks inside Metropolis chains. Whenever proposed edits are separated by more than $2L$ hops on a fixed graph, private light-cone evaluations share a single cache snapshot and commit any accepted subset identically to a fresh forward pass, with sequential acceptance tests sufficing for nonlinear pooled readouts. Across seven interatomic potentials, double-precision energy differences match full evaluation within $2.34\times10^{-9}$\,eV. Four potentials gain 3.23--8.81$\times$ in double precision and 3.48--8.69$\times$ in mixed precision over pruned local recomputation at 128,000 atoms, three reach at least 95\% four-GPU efficiency, and for MatterSim-5M at 35,152 atoms mixed precision preserves seven alloy-order means within $\pm0.002$.

The present analysis applies to fixed-graph, finite-range message-passing potentials; extending incremental caching to long-range global attention, distributed nonlinear readouts and evolving geometries is a natural next step. Likewise, our reachability guarantee covers single-phase swaps without bounding mixing time, leaving convergence-rate analysis near ordering transitions for future work.

\section*{Impact Statement}

Faster exact sampling lowers the computational barrier to evaluating pretrained interatomic potentials at large scales in materials discovery. Because low Monte Carlo variance does not guarantee physical fidelity of the underlying potential or fixed-lattice approximation, downstream screening in new chemical regimes should pair accelerated sampling with independent first-principles validation.

\clearpage
{\small\bibliographystyle{ieeenat_fullname_doi}\bibliography{main}}
\end{document}